\pdfoutput=1
\documentclass{article}
\usepackage[logo]{ace_template}

\usepackage{mathtools}
\usepackage{amssymb}
\usepackage{amsthm}
\usepackage{bm}
\usepackage{nicefrac}
\usepackage{siunitx}
\usepackage{textcomp}
\usepackage{etoolbox}
\robustify\bfseries
\usepackage{placeins}
\usepackage{graphicx}
\usepackage[table]{xcolor}
\usepackage{cutwin}
\usepackage{enumitem}
\usepackage{rotating}
\usepackage{adjustbox}
\usepackage{tcolorbox}
\usepackage{fbox}
\usepackage{array}
\usepackage{booktabs}
\usepackage{multirow}
\usepackage{makecell}
\usepackage{tabularx}
\usepackage{arydshln}
\usepackage{xspace}
\usepackage{subcaption}
\usepackage[normalem]{ulem}
\usepackage{marvosym}

\usepackage{bbding}
\usepackage{pifont}
\usepackage{algpseudocode}

\definecolor{mypurple}{RGB}{160,80,200}
\definecolor{hsyblue}{RGB}{0,90,200}
\definecolor{hsygray}{RGB}{140,140,140}
\definecolor{cvprblue}{rgb}{0.21,0.49,0.74}
\definecolor{sgreen}{RGB}{30,150,30}
\definecolor{mycolor_blue}{HTML}{E7EFFA}
\definecolor{mycolor_green}{HTML}{E6F8E0}
\definecolor{mycolor_gray}{HTML}{ECECEC}
\definecolor{pearDark}{HTML}{2980B9}
\definecolor{textcolor1}{rgb}{0.25,0.5,0.5}
\definecolor{textcolor2}{rgb}{0.7,0.25,0.25}
\definecolor{linkc}{rgb}{0,0.44,0.74}
\definecolor{eqc}{rgb}{1,0,0}
\definecolor{myy}{RGB}{126,95,0}
\definecolor{mygray}{gray}{0.9}
\definecolor{bblue}{RGB}{30,80,120}
\definecolor{mygray1}{gray}{0.7}
\definecolor{ggray}{RGB}{127,127,127}
\definecolor{mygreen}{RGB}{93,174,86}
\definecolor{citecolor}{HTML}{229954}
\definecolor{light_green}{HTML}{F5FFFA}
\definecolor{LightCyan}{rgb}{0.88,1,1}
\definecolor{scolor}{RGB}{111,168,220}
\definecolor{hcolor}{RGB}{111,176,81}
\definecolor{ocolor}{RGB}{224,103,102}
\definecolor{wcolor}{RGB}{246,178,107}

\def\BibTeX{{\rm B\kern-.05em{\sc i\kern-.025em b}\kern-.08em
    T\kern-.1667em\lower.7ex\hbox{E}\kern-.125emX}}

\usepackage[capitalize,nameinlink]{cleveref}
\crefname{equation}{}{}
\Crefname{equation}{Equation}{Equations}

\title{Reflex-RUA: Fast and Cost-Effective Robot Use Agents via Co-Evolved Wrappers and Mixture-of-Policies}

\date{December 30, 2026}

\author{
  \sffamily\bfseries
  Weifeng Lin$^{1*\dagger}$ \And
  Xuecheng Wu$^{1*}$ \And
  Ruiqi Yan$^{2*}$ \And
  Chaojun Ni$^{3*}$ \And
  Haotian Hou$^{1}$ \And
  Ganlong Zhao$^{1}$ \AND
  Yuning Zhang$^{1}$ \And
  Yufei Liu$^{2}$ \And
  Hao Li$^{1}$ \And
  Huangxuan Lin$^{1}$ \And
  Xuanyao Tian$^{4}$ \And
  Yitao Huang$^{4}$ \AND
  Siyuan Huang$^{4\dagger}$ \And
  Jianbo Liu$^{4}$ \And
  Xiaogang Wang$^{1}$ \And
  Hongsheng Li$^{1{\,\scalebox{0.75}{\normalfont\Letter}}}$
  \\[6pt]
  \mdseries\small
  \begin{tabular}[t]{@{}l@{}}
    $^{1}$MMLab, CUHK \quad
    $^{2}$Shanghai Jiao Tong University \quad
    $^{3}$Peking University \quad
    $^{4}$ACE Inc.
  \end{tabular}
}

\makeatletter
\newcommand\blfootnote[1]{%
  \begingroup
  \renewcommand\thefootnote{}%
  \long\def\@makefntext##1{\parindent 0em\noindent ##1}%
  \footnotetext{#1}%
  \endgroup
}
\makeatother

\begin{document}
\maketitle

\begin{abstract}
Robot Use Agents (RUAs) enable vision-language models (VLMs) to control robots through closed-loop planning, tool use, and verification, but calling a large VLM at every control step is slow and costly. Pairing a frontier VLM (System~2) with a fast action policy (System~1) promises lower runtime and cost, yet existing hierarchical RUAs still face instruction mismatch, frequent and costly VLM verification, and poor failure recovery in novel scenes. To address these issues, we present Reflex-RUA, an efficient hierarchical RUA built on three core designs. First, a fast--slow mixture-of-policies routes routine manipulation to ReflexWAM, a world-action model trained on 1.56M fine-grained subtasks, and switches to a slow VLM-driven 3D-grounded branch for error recovery, stalls, and precision-critical steps. Second, a learnable wrapper of two lightweight VLMs reduces VLM overhead during execution: an advisor supplies in-distribution subtask phrasing to prevent costly retries, while a fast judge monitors execution on the fly and wakes System~2 only when needed. Third, offline recursive co-evolution improves the system iteratively: an external agent diagnoses failures to refine harness strategies and its own diagnosis process, while data flywheels retrain both wrapper models from closed-loop rollouts. Our framework offers two modes: in Reflex-RUA-Turbo, System~2 decides when to use each branch for peak accuracy, whereas Reflex-RUA-Flash defaults to the fast branch and turns to the slow branch only upon execution errors, failures, or stalls. On RoboDojo, Reflex-RUA-Turbo achieves 80.1\% success and an 83.5 progress score across all five dimensions, cutting API cost by 86.9\% over RoboProbe and by 31.9\% over HexaShell. Reflex-RUA-Flash reaches 71.5\% success and a 77.6 progress score while cutting API cost by 69.7\% and runtime by 31.6\% compared to HexaShell.

\end{abstract}

\blfootnote{$^*$Equal contribution. \quad $^\dagger$Project lead. \quad $^{{\scalebox{0.75}{\normalfont\Letter}}}$Corresponding author.}

\section{Introduction}
\label{sec:intro}

\begin{figure}[t!]
\centering
\includegraphics[width=\textwidth]{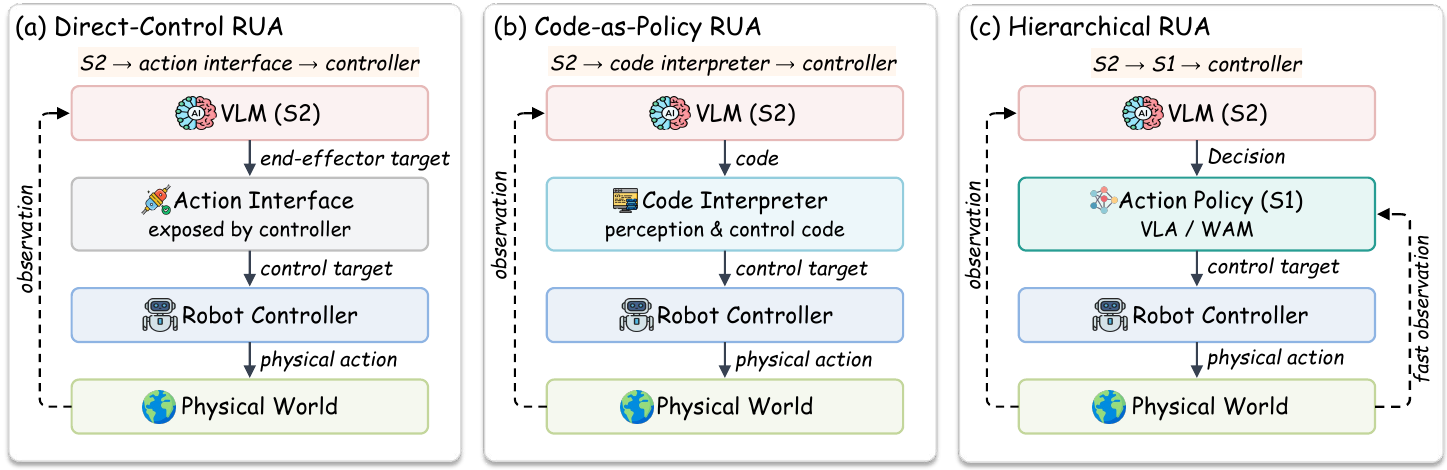}
\vspace{-1.4em}
\caption{\textbf{Three mainstream RUA paradigms.} (a)~In direct-control RUA, a VLM (S2) drives the robot controller through an action interface. (b)~In code-as-policy RUA, S2 writes code executed by a code interpreter to generate control targets. (c)~In hierarchical RUA, S2 guides an action policy (S1) that runs a fast local observation loop.}
\vspace{-1.0em}
\label{fig:rua_paradigms}
\end{figure}

Vision-language models (VLMs)~\cite{openai2026astra,qwen2026qwen35} enable Robot Use Agents (RUAs) to control robots through closed-loop planning, tool use, and verification~\cite{zhang2026roboprobe,galbot2026astra,grid2026envisioning}. As shown in Fig.~\ref{fig:rua_paradigms}(a--b), direct-control RUAs predict end-effector targets directly~\cite{galbot2026astra,tang2026pear,li2026solve}, while code-as-policy RUAs write and debug perception-and-control programs~\cite{chu2026openrua,gao2026hexashell,lu2026aspire}. Both generalize well to novel scenes and recover from errors. However, calling a large VLM at every control step is slow and costly~\cite{yang2026astranomy}, and continuous, contact-rich motions remain hard to specify in language or code.

Action foundation models offer the complementary strength, evolving from vision-language-action (VLA) models~\cite{kim2025openvla,pi05,ACE-Ego-0} to world-action models (WAMs) that jointly model visual dynamics and control~\cite{Fast-wam,bi2026motus}. Trained on large-scale interaction data, these policies execute continuous, contact-rich motions rapidly and at low cost, yet they struggle with diverse instructions, unfamiliar scenes, and failure recovery. Hierarchical RUAs (Fig.~\ref{fig:rua_paradigms}(c)) aim to combine both strengths by pairing a frontier VLM as System~2 (S2) with a fast action policy as System~1 (S1)~\cite{grid2026envisioning,manifold2026r2si,gemini2025robotics15,shi2025hirobot}, uniting high-level reasoning with fast, low-cost robot execution.

Simply combining the two, however, does not automatically make control faster or more accurate. In Astranomy~\cite{yang2026astranomy}, pairing GPT-6 Astra with a WAM reaches only 66.5\% success on RoboLab-120, compared to 74.8\% when S2 predicts actions directly. Existing hierarchical systems remain bottlenecked on both sides. On the planning side, static harnesses leave S2 unaware of which instructions the policy can follow and when a subtask finishes. S2 must then repeatedly inspect raw observations, causing instruction mismatch, wasted retries, and high latency and token cost~\cite{hu2026orchestrating,wang2026justrua,song2026faer,wei2026scoper}. On the execution side, action policies still misread open-vocabulary commands, fail in unfamiliar scenes, or stall without a reliable fallback. Together, these two bottlenecks limit hierarchical RUAs, leaving a wide gap between VLM reasoning and fast, reliable manipulation.

To address these issues, we present Reflex-RUA, an efficient hierarchical RUA that wraps a frontier VLM (S2) in an evolvable execution harness built on three designs. First, a \emph{fast--slow mixture-of-policies} routes routine manipulation to ReflexWAM, our world-action model trained on 1.56M fine-grained subtasks combining 70.7K native-subtask episodes with 117.6K episodes decomposed by our agentic subtask data engine. This atomic supervision lets ReflexWAM follow step-by-step instructions and lets S2 compose subtasks into new long-horizon tasks. For error recovery, stalls, or precision-critical steps, S2 can instead take over through a slow branch using sparse waypoints grounded by 3D point queries and executed by a motion planner. Second, a \emph{learnable wrapper} of two lightweight VLMs reduces S2 overhead during execution. Conditioned on task history, a VLM advisor supplies in-distribution subtask phrasing so S2 can invoke ReflexWAM without costly retries. In parallel, a fast judge monitors execution on the fly and wakes S2 only upon signs of completion, failure, or stalling~\cite{almeida2026jev}. Third, \emph{offline recursive co-evolution} iteratively lowers failures and S2 reasoning overhead. An external agent diagnoses failure trajectories to refine both harness strategies and its own diagnosis process, adopting only updates that improve closed-loop performance, while data flywheels fold closed-loop rollouts back to retrain both wrapper models.

To serve different speed and budget targets, our framework offers two operating modes. In Reflex-RUA-Turbo, S2 decides at every step when to use the fast or slow branch, maximizing accuracy with persistent shared context. Reflex-RUA-Flash defaults to the fast branch and turns to the slow branch only upon execution errors, failures, or stalls, favoring speed and low cost. On RoboDojo~\cite{chen2026robodojo}, across Generalization, Precision, Long-Horizon, Memory, and Open-Vocabulary Instruction Following, Reflex-RUA-Turbo reaches 80.1\% success and an 83.5 progress score while cutting API cost by 86.9\% over RoboProbe~\cite{zhang2026roboprobe} and by 31.9\% with 8.8\% shorter runtime over HexaShell~\cite{gao2026hexashell}. Reflex-RUA-Flash achieves 71.5\% success and a 77.6 progress score while cutting runtime by 25.0\% and API cost by 55.6\% relative to Reflex-RUA-Turbo, delivering 69.7\% lower cost and 31.6\% shorter runtime than HexaShell.

\section{Related Work}
\label{sec:related_work}

\subsection{Robot Use Agents}

Robot Use Agents (RUAs) leverage vision-language models~\cite{openai2026astra,qwen2026qwen35} for closed-loop robotic planning and control~\cite{grid2026envisioning}, falling into three main paradigms. Direct-control RUAs bypass learned action policies and predict end-effector targets directly~\cite{zhang2026roboprobe,galbot2026astra,yang2026astranomy,tang2026pear,li2026solve}, whereas code-as-policy RUAs write and debug perception-and-control programs~\cite{liang2023cap,chu2026openrua,gao2026hexashell,fu2026capx,lu2026aspire}. Both generalize well to novel scenes, yet they struggle with contact-rich continuous manipulation and remain slow and costly due to repeated VLM calls~\cite{grid2026envisioning,xu2026rtsafe}. Hierarchical RUAs offload routine control to action policies~\cite{ahn2022saycan,huang2023inner,shi2025hirobot,gemini2025robotics15,manifold2026r2si}, but these policies often fail when S2 commands fall outside their training distribution~\cite{jeong2026steering,hu2026orchestrating,han2026embodiedskillbench}, and S2 still incurs high latency and token overhead verifying raw observations. Recent harnesses address isolated pieces, including evidence-based verification~\cite{wei2026scoper}, event-triggered skill projection~\cite{gu2026harnesswam}, review scheduling~\cite{lin2026fastharness}, and dedicated failure detection~\cite{pacaud2025guardian}. In contrast, Reflex-RUA unifies a fast action policy, a learnable wrapper, and selective 3D-grounded S2 takeover in one framework.

\subsection{World-Action Models}

World-Action Models (WAMs) jointly predict future visual dynamics and robot actions, extending standard visuomotor policies with visual foresight. Early work explores video generation with inverse dynamics, joint video--action diffusion, and latent-dynamics modeling, as in DreamGen~\cite{Jang2025DreamGen}, UWM~\cite{Zhu2025UWM}, DreamZero~\cite{ye2026dreamzero}, Motus~\cite{bi2026motus}, and LDA-1B~\cite{lyu2026lda1b}. To improve speed and scalability, recent WAMs decouple future imagination from action decoding, add visual memory, or scale multi-source training, as in GigaWorld-Policy~\cite{Ye2026GigaWorldPolicy}, Fast-WAM~\cite{Fast-wam}, OpenWAM~\cite{Yu2026OpenWAM}, InternW0-$\Delta$~\cite{miao2026internw0delta}, Motubrain 2.0~\cite{motubrain2026wam}, and SANA-Robot~\cite{zhao2026sanarobot}. However, most WAMs condition on coarse global task goals and remain hard for S2 to steer step by step. Recent models move toward finer granularity through event-level modeling in WALL-WM~\cite{li2026wallwm}, VPP2~\cite{guo2026vpp2}, and WorldScape Policy 2.0~\cite{Su2026WorldScape}, or subtask-conditioned planning in DSWAM~\cite{Zhu2026DSWAM}. Building on this direction, ReflexWAM is trained on fine-grained subtasks so S2 can invoke it reliably in closed loop.

\subsection{Agentic Self-Improvement}

Continual agent improvement spans three update layers. Artifact-level methods store external memories or reflections over frozen models~\cite{shinn2023reflexion,wang2024voyager}, which is lightweight but bloats context without improving robot control. Harness-level methods rewrite prompts, workflows, or runtime code~\cite{yang2024opro,zhang2025aflow,zhang2025dgm,xu2026harness2,pan2026harnesspro,lu2026aspire}, iterating cheaply yet remaining capped by frozen policies. Parameter-level methods update model weights from interaction experience for LLMs~\cite{zelikman2022star,yuan2024selfrewarding} and robot policies~\cite{physical2025pi06,xiao2026enpire,bi2026motus2}, raising accuracy at higher training cost and risk of forgetting. Beyond single-layer updates, recursive self-improvement (RSI) strengthens both the task solver and the improver under fixed validation criteria~\cite{duan2026rsi,grid2026envisioning,yuan2024selfrewarding}, by jointly evolving task solutions and reflection rules~\cite{zelikman2024stop,fernando2024promptbreeder,xu2026harness2}. In embodied robotics, recent RSI systems formalize physical constraints~\cite{zhou2026physicalrsi}, evolve reusable code skills and lessons in EmbodiedEvo~\cite{li2026embodiedevo} and PyRUA-REAL~\cite{wang2026pyruareal}, or co-evolve harnesses with learned policies in RoboRSI~\cite{wen2026roborsi} and R$^{2}$SI~\cite{manifold2026r2si}. Reflex-RUA combines harness-level RSI with lightweight wrapper updates, improving both harness strategies and wrapper models.

\section{Reflex-RUA Framework}
\label{sec:method}

\subsection{Overview}
\label{sec:method-overview}

\begin{figure}[t!]
\centering
\includegraphics[width=\textwidth]{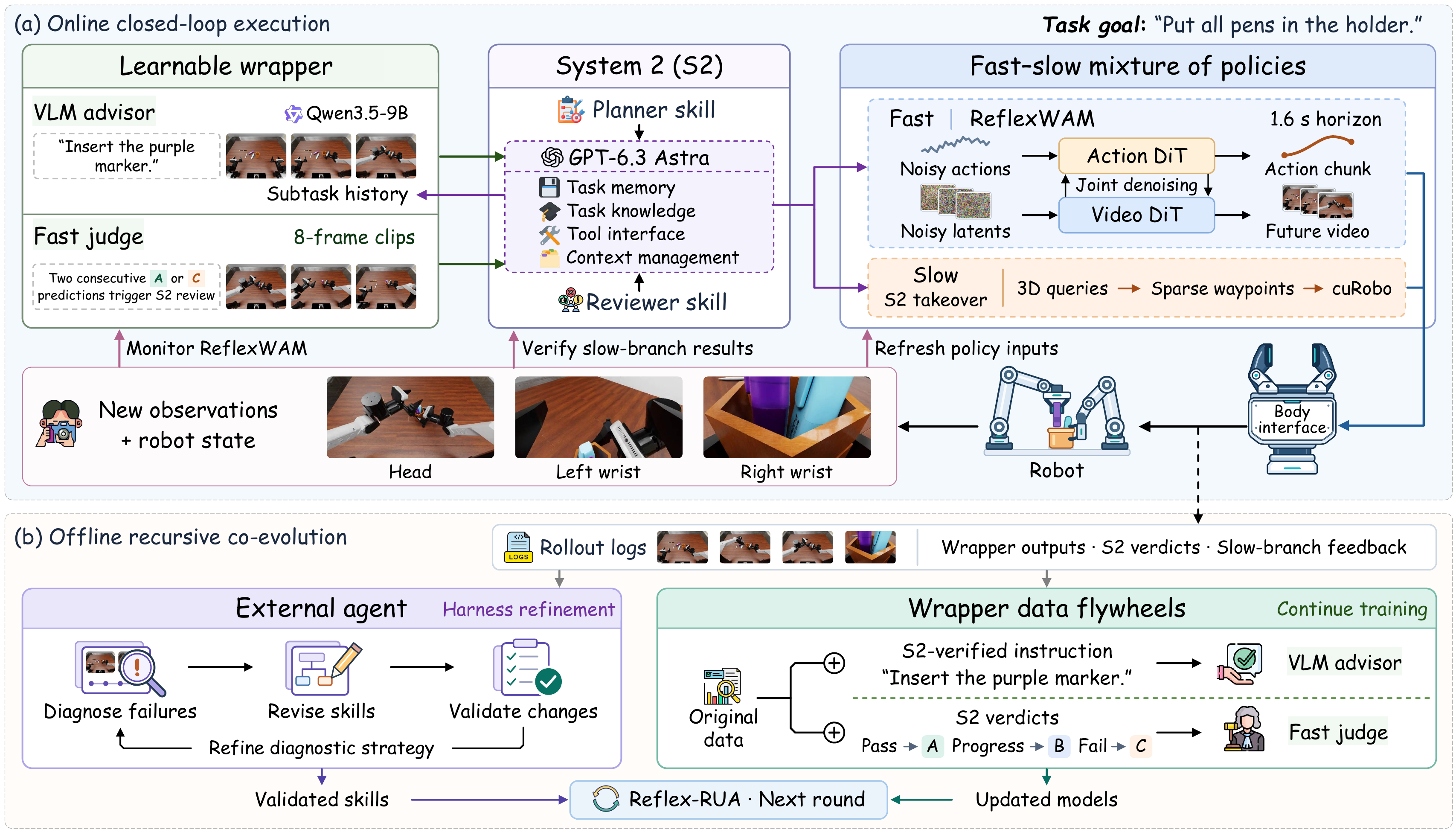}
\par\vspace{-0.55em}
\caption{\textbf{Overview of the Reflex-RUA framework.} (a)~\textbf{Online closed-loop execution:} System~2 (S2) routes routine subtasks to ReflexWAM with phrasing from the VLM advisor, or takes over via 3D-grounded sparse waypoints executed by cuRobo. While ReflexWAM runs, the fast judge screens 8-frame clips and wakes S2 on two consecutive \texttt{A} (completed) or \texttt{C} (failed or stalled) predictions. (b)~\textbf{Offline recursive co-evolution:} an external agent audits rollout logs to refine harness skills and its own diagnosis under closed-loop validation, while data flywheels retrain the advisor and fast judge from S2-verified rollouts.}
\vspace{-0.4em}
\label{fig:overall_framework}
\end{figure}

\noindent\textbf{Framework architecture.}
As shown in Fig.~\ref{fig:overall_framework}, Reflex-RUA is an efficient hierarchical RUA built around a frontier VLM (GPT-6.3 Astra) as System~2 (S2). Given a task goal, multi-view RGB images, and proprioception, S2 plans each step and verifies progress from compact visual evidence. The execution harness wraps S2 with orchestration logic, prompt-level planner and reviewer skills, and robot tools, connecting S2 to a fast--slow mixture-of-policies (Sec.~\ref{sec:method-mop}) and a learnable wrapper (Sec.~\ref{sec:method-wrapper}). The mixture-of-policies pairs ReflexWAM for routine manipulation with a 3D-grounded sparse-waypoint slow branch for error or precision recovery, while the learnable wrapper embeds two lightweight local VLMs---a VLM advisor and a fast judge---to align phrasing and monitor execution.

\noindent\textbf{Closed-loop operation.}
At each turn, the harness supplies S2 with current observations, verified task progress, and a candidate subtask from the advisor. S2 then either routes a subtask to ReflexWAM or invokes the slow branch to query 3D points and output sparse waypoints for the motion planner. While ReflexWAM executes, the fast judge screens incoming frames continuously, keeping S2 idle until the subtask finishes, stalls, or fails. When the slow branch runs, the motion planner executes the 3D waypoints and returns updated observations. After each step, S2 reviews compact visual evidence, updates task progress, and decides whether to advance or recover until the task goal is achieved or the time budget expires.

\noindent\textbf{Dual operating modes.}
Built upon the same action policies and learnable wrapper, our framework supports two operating modes. Reflex-RUA-Turbo targets peak accuracy: S2 runs in a single persistent session with full episode context and decides at each step when to use ReflexWAM and when to use the slow branch. Reflex-RUA-Flash prioritizes speed and low cost: it reuses a shared cached prompt prefix with concise per-step updates, sends every subtask to ReflexWAM first, and turns to the slow branch only upon execution errors, confirmed failures, or unrecoverable stalls.

\subsection{Fast--Slow Mixture-of-Policies}
\label{sec:method-mop}

Routine contact-rich manipulation and fast reactive motions favor a continuous action policy, whereas precision-critical steps, stalls, and failure recovery require S2 reasoning and direct intervention. Reflex-RUA combines both in a fast--slow mixture-of-policies. The two policies share the same closed-loop state, carrying live multi-view observations, proprioception, and verified task progress across switches without resetting the episode.

\subsubsection{Fast Action Policy: ReflexWAM}
\label{sec:method-reflexwam}

\noindent\textbf{Multi-embodiment inputs and visual memory.}
At each control step, ReflexWAM takes three camera views from the head and dual wrists, robot proprioception, and a natural-language subtask instruction. To train a single policy across diverse robots, we normalize valid proprioceptive channels and map each robot's actions into a 41-dimensional shared action space (16 dimensions per arm for delta pose, gripper, and hand, plus 9 for base velocity, waist, and head). Binary masks mark unavailable dimensions, and a learned embodiment soft prompt identifies each robot. To capture visual history across an episode, ReflexWAM prepends two visual memory latents to the video sequence: an initial-frame memory latent of the starting scene and a short-term memory latent compressing the past 1.6\,s of observations through a frozen video VAE. Both memory latents use causal attention within the visual prefix and are independently dropped during training for robustness.

\noindent\textbf{Two-stage video--action inference.}
ReflexWAM is a two-branch Mixture-of-Transformers (MoT) flow-matching model that pairs a video expert with an action expert to predict future video frames and an $H$-step action chunk over a 1.6\,s horizon, matching the short-term memory window. The video expert is initialized from the pretrained Wan2.2-TI2V-5B video diffusion model~\cite{wan2025wan} with its frozen 3D causal video VAE and text encoder, while the 30-layer diffusion transformer action expert (ActionDiT) is randomly initialized and coupled to the video expert via joint self-attention. Inference runs in two flow-matching denoising stages. Starting from noise, the video expert first runs $N_{\mathrm{w}}$ warm-up denoising steps while holding the visual memory and current-frame latents fixed, building a scene-consistent future rollout. Next, the video and action experts run $N_{\mathrm{j}}$ joint denoising steps with bidirectional attention between future video latents and action tokens so visual foresight guides the denoised action chunk, which is then denormalized and mapped back to the target robot's action space.

\noindent\textbf{Two-stage training.}
We train ReflexWAM in two stages on the multi-source corpus detailed in Sec.~\ref{sec:data-overview} and Fig.~\ref{fig:data-stats}(c), which spans 10.7K hours of distinct footage.
During \emph{pre-training}, we train across all data sources in the shared action space, aligning 5\,Hz video frames with 1.6\,s action chunks. We balance sampling across sources and mix subtask and episode-goal data at a $2{:}1$ ratio whenever both are available.
In \emph{supervised fine-tuning}, we adapt ReflexWAM to each target benchmark using fine-grained subtask demonstrations so it follows S2's step-by-step instructions.

\subsubsection{Slow Policy: 3D-Grounded Sparse Waypoint Control}
\label{sec:method-slow-policy}

When execution errors, stalls, or precision demands exceed ReflexWAM's capabilities, S2 switches to our slow branch, generating 3D-grounded sparse waypoints for the collision-aware motion planner cuRobo~\cite{sundaralingam2023curobo}.

\noindent\textbf{On-demand 3D point queries.}
Estimating metric 3D poses from 2D RGB images alone faces depth ambiguity, especially on elevated, stacked, or tilted objects. We therefore equip S2 with on-demand 3D point queries based on multi-view geometry, requiring no extra learned perception or depth models. Given pixel coordinates queried by S2 on a calibrated head or wrist image, the slow branch matches that point across current and recent buffered views to triangulate its 3D world coordinates. When no reliable multi-view match is found, it falls back to intersecting the pixel ray with the tabletop plane. Without moving the robot, S2 can inspect target positions, alignment axes, and relative offsets before acting.

\noindent\textbf{Sparse waypoints and motion planning.}
Given multi-view images, robot state, and queried 3D points, S2 outputs a short sequence of end-effector waypoints---target poses and gripper states for each arm. Each call can chain several motions and pause for a visual check before contact-sensitive steps. cuRobo plans trajectories that avoid self-collision and satisfy tabletop clearance and workspace limits, reporting execution status or planning failures back to S2. Chaining motions per call requires far fewer S2 turns than step-by-step control.

\subsection{Learnable Wrapper}
\label{sec:method-wrapper}

Static harnesses force S2 to guess subtask phrasing for ReflexWAM and verify progress from visual feedback, causing instruction mismatch, latency, and token overhead. We address both issues by embedding two lightweight VLMs into the harness: a VLM advisor and a fast judge.

\subsubsection{VLM Advisor for Instruction Alignment}
\label{sec:method-advisor}

Frontier VLMs often phrase subtasks too broadly or differently from ReflexWAM's training instructions. For example, S2 may say ``put the purple pen in the holder'' instead of the atomic command ``Hold the pen holder while the right hand places the purple marker into it,'' leading to execution failures and wasted retries. To bridge this gap, we fine-tune Qwen3.5-9B~\cite{qwen2026qwen35} as a lightweight VLM advisor on the eight subtask sources marked in Fig.~\ref{fig:data-stats}(c). Given the task goal, the initial frame, and the completed subtasks with their final frames, the advisor predicts the next subtask in ReflexWAM's phrasing style. At runtime, the harness updates this history after each completed subtask and passes the prediction to S2 as a phrasing reference rather than a fixed plan. S2 keeps full control over what to do next, using the advisor's wording to invoke ReflexWAM reliably.

\subsubsection{Fast Judge for Online Verification}
\label{sec:method-judge}

While ReflexWAM executes, the system must detect when a subtask finishes or fails. Asking S2 to monitor continuously is slow and costly, while trusting a small model alone causes noisy switches and false alarms. We therefore combine a single-pass fast judge for online screening with on-demand S2 review.

\noindent\textbf{Single-pass scoring and training.}
Built on Intern-Decision-4B~\cite{interndecision2026}, the fast judge follows the Jev paradigm~\cite{almeida2026jev}. Given a recent 8-frame clip of the subtask, the task goal, and the subtask instruction, it runs a single forward pass without slow word-by-word autoregressive decoding and predicts three outcomes at a decision token: \texttt{A} for completed, \texttt{B} for not completed, and \texttt{C} for failed or stalled. To prevent failure detection from overfitting to scene appearance, we build \texttt{C} examples in two ways. From failed episodes, we label the final failure clip as \texttt{C} and earlier in-progress clips from the same episode as \texttt{B}. From successful episodes, we create synthetic stalls by repeating earlier frames at the end of a clip. The six sources marked in Fig.~\ref{fig:data-stats}(c) provide 161.1K subtask episodes for training. We freeze the vision encoder and fine-tune the language backbone with cross-entropy loss at the decision token.

\noindent\textbf{Online screening and S2 review.}
While ReflexWAM executes, the harness queries the fast judge every 400\,ms. A \texttt{B} prediction lets execution continue without waking S2. Upon a first \texttt{A} or \texttt{C} signal, the polling interval tightens to 200\,ms, and two consecutive \texttt{A} or \texttt{C} predictions trigger S2 review to filter out single-clip noise. When triggered, S2 inspects a short clip of recent frames and outputs one of four verdicts: \texttt{pass} advances to the next subtask, \texttt{progress} or \texttt{inconclusive} resumes ReflexWAM, and \texttt{fail} triggers replanning or slow-branch takeover. To avoid confirmation bias, S2 evaluates these frames directly without seeing the fast judge's scores.

\subsection{Offline Recursive Co-Evolution}
\label{sec:method-coevolution}

A fixed system cannot learn from execution failures or keep lowering its S2 overhead. Between deployment rounds, Reflex-RUA runs an offline recursive co-evolution loop that refines the harness strategies in Sec.~\ref{sec:co-evolution-agent} and retrains the wrapper models in Sec.~\ref{sec:co-evolution-flywheels}. Both loops learn from recorded rollouts, focusing on failed trajectories.

\subsubsection{Harness Strategy Co-Evolution}
\label{sec:co-evolution-agent}

\noindent\textbf{Failure attribution.}
Having the deployed agent critique itself online increases runtime context, while the agent still tends to overlook its own systematic errors. Instead, an offline external agent audits recorded rollout logs, including visual keyframes, wrapper outputs, S2 verdicts, and slow-branch feedback. It identifies causes of four failure types: phrasing mismatch, missed or false verification triggers, poor fast--slow routing, and slow-branch execution errors.

\noindent\textbf{Validation-gated co-evolution.}
From these failure cases, the external agent extracts general guidelines to refine the harness's planning, verification, and recovery strategies. It also tracks which fixes actually improve performance and refines how it diagnoses future failures. All co-evolution rollouts and validation gating run in our internal simulation environments and tasks, strictly isolated from the RoboDojo evaluation splits. Every candidate update is re-tested in closed-loop rollouts and adopted only if it improves performance without hurting existing tasks.

\subsubsection{Wrapper Data Flywheels}
\label{sec:co-evolution-flywheels}

Both the VLM advisor and the fast judge start from offline subtask datasets and face distribution shifts during deployment. Recorded deployment trajectories naturally provide supervision, as S2 verifies or revises advisor suggestions and reviews judge decisions during execution. For the advisor, we extract verified and revised subtask instructions from these logs. For the fast judge, we map S2's \texttt{pass}, \texttt{progress}, and \texttt{fail} verdicts to \texttt{A}, \texttt{B}, and \texttt{C} labels across both confirmed and overridden triggers, omitting \texttt{inconclusive} cases. We then continue fine-tuning both models on a balanced mixture of their initial training data and the collected rollout pool.

\section{Agentic Subtask Data Engine}
\label{sec:Data}

\begin{figure}[t!]
\centering
\includegraphics[width=\textwidth]{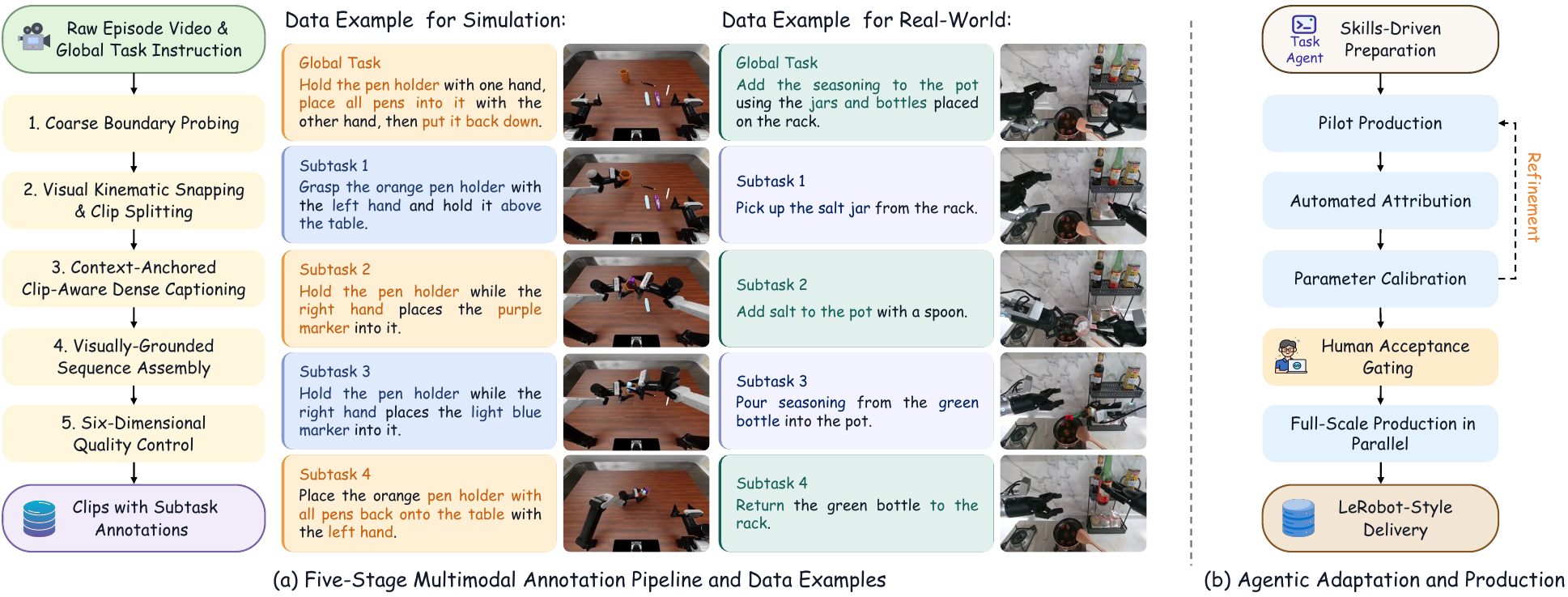}
\vspace{-1.4em}
\caption{\textbf{Overview of the agentic subtask data engine.} (a)~\textbf{Annotation pipeline and examples:} five stages turn raw videos and global task instructions into verified subtask clips, shown alongside simulation and real-world examples. (b)~\textbf{Agentic adaptation and production:} coding agents adapt the pipeline to each new dataset through pilot runs and parameter calibration, followed by human approval, parallel production, and LeRobot export.}
\vspace{-0.8em}
\label{fig:data-engine}
\end{figure}

ReflexWAM, the VLM advisor, and the fast judge all rely on consistent subtask supervision. When planning, execution, and verification share the same subtask boundaries and phrasing, S2 can delegate cleanly without constant visual checks. To produce this supervision at scale, we build an agentic subtask data engine that decomposes a $T$-frame video $\mathbf{V} = \{I_0, \dots, I_{T-1}\}$ and a global goal $g$ into an ordered subtask sequence $\mathcal{S} = \{(u_k, [s_k, e_k])\}_{k=1}^{K}$ with a quality verdict. As illustrated in Fig.~\ref{fig:data-engine}, it pairs a five-stage annotation pipeline (Sec.~\ref{sec:data-engine}) with an agentic production workflow (Sec.~\ref{sec:data-infra}), annotating 117.6K episodes across 2.01K hours (Sec.~\ref{sec:data-overview}).

\subsection{Five-Stage Multimodal Annotation Pipeline}
\label{sec:data-engine}

\begin{figure}[t!]
\centering
\includegraphics[width=\textwidth]{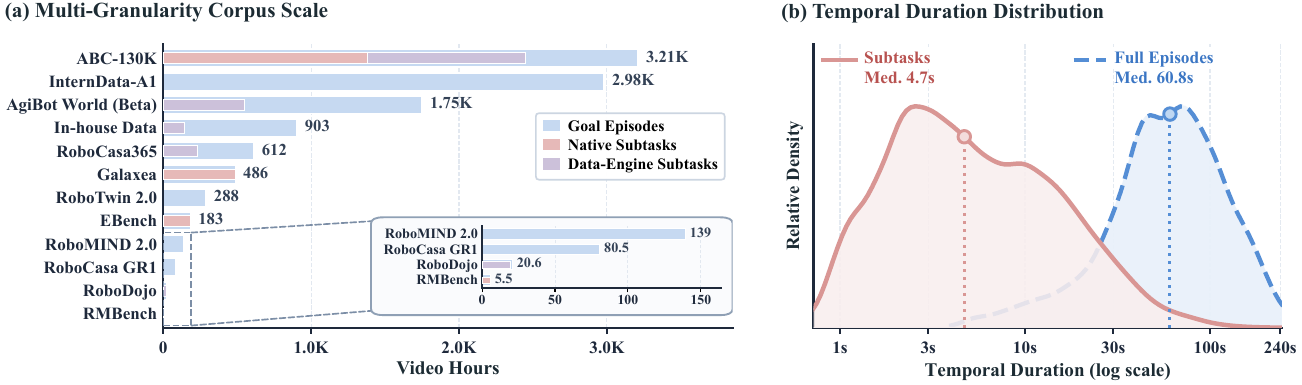}

\vspace{0.40em}
{\raggedright\sffamily\bfseries\footnotesize\color{acefg}(c) Source-Level Breakdown and Module Usage\par}
\vspace{0.20em}
\footnotesize
\setlength{\tabcolsep}{4.7pt}
\begin{tabular}{@{}llrrrccc@{}}
\toprule
Data Source & Domain & Goal (Eps / h) & Native Subtasks (Eps / h) & Data-Engine Subtasks (Eps / h) & WAM & Advisor & Judge \\
\midrule
RoboDojo~\cite{chen2026robodojo} & Sim & 3.5K / \phantom{0}20.6 & --- & 3.5K / \phantom{0}19.7 & \ding{51} & \ding{51} & \ding{51} \\
RoboCasa365~\cite{RoboCasa365} & Sim & 57.4K / 612.0 & --- & 14.6K / 230.5 & \ding{51} & \ding{51} & \ding{51} \\
RMBench~\cite{chen2026rmbench} & Sim & 500 / \phantom{00}5.5 & 500 / \phantom{00}5.5 & --- & \ding{51} & \ding{51} & \ding{51} \\
EBench~\cite{gao2026ebench} & Sim & 6.6K / 182.9 & 6.6K / 182.9 & --- & \ding{51} & \ding{51} & --- \\
InternData-A1~\cite{tian2025interndata} & Sim & 466.4K / 2.98K & --- & --- & \ding{51} & --- & --- \\
RoboTwin 2.0~\cite{chen2025robotwin2} & Sim & 105.2K / 288.3 & --- & --- & \ding{51} & --- & --- \\
RoboCasa GR1~\cite{bjorck2025gr00tn1} & Sim & 24.0K / \phantom{0}80.5 & --- & --- & \ding{51} & --- & --- \\
AgiBot World (Beta)~\cite{bu2025agibot} & Real & 103.5K / 1.75K & --- & 25.2K / 547.5 & \ding{51} & \ding{51} & \ding{51} \\
ABC-130K~\cite{abc130k2026} & Real & 118.0K / 3.21K & 43.0K / 1.38K & 25.1K / 1.07K & \ding{51} & \ding{51} & \ding{51} \\
Galaxea~\cite{galaxea2025g0} & Real & 20.6K / 486.2 & 20.6K / 485.9 & --- & \ding{51} & \ding{51} & --- \\
RoboMIND 2.0~\cite{hou2025robomind2} & Real & 15.5K / 139.3 & --- & --- & \ding{51} & --- & --- \\
In-house Data & Real & 341.2K / 903.0 & --- & 49.2K / 144.6 & \ding{51} & \ding{51} & \ding{51} \\
\midrule
\textbf{Total} & --- & \textbf{1.26M / 10.7K} & \textbf{70.7K / 2.05K} & \textbf{117.6K / 2.01K} & \textbf{12} & \textbf{8} & \textbf{6} \\
\bottomrule
\end{tabular}
\vspace{0.35em}
\caption{\textbf{Data overview for Reflex-RUA.} (a)~Video hours across all 12 data sources, with native and data-engine subtask coverage nested inside each source's episode-goal footage. (b)~Duration distributions across the eight subtask-annotated sources, comparing decomposed subtasks at a median of 4.7\,s against full episodes at 60.8\,s. (c)~Source-level episode and hour counts with module usage across ReflexWAM, the VLM advisor, and the fast judge.}
\label{fig:data-stats}
\vspace{-0.8em}
\end{figure}

As shown in Fig.~\ref{fig:data-engine}(a), each episode passes sequentially through five stages that combine Qwen3.7-Plus~\cite{qwen2026qwen37plus} with visual motion priors to probe boundaries, caption clips, assemble subtasks, and verify sequence quality.

\noindent\textbf{1.~Coarse boundary probing.} We sample frames at a fixed stride, using overlapping windows on long episodes so brief transitions are not missed. Guided by a high-recall prompt, the VLM proposes candidate split frames of two types: post-completion pauses after arm retraction, and transitions in the manipulated object or motion rhythm.

\noindent\textbf{2.~Visual kinematic snapping and clip splitting.} Raw VLM boundary proposals often jitter in time, and robot proprioception is often unavailable across public datasets. We therefore align boundaries directly to visual motion, optionally incorporating joint-velocity cues when robot states are available. From downsampled grayscale frames $\tilde{I}_t$ on a pixel grid $\Omega$, we compute the fraction of changed pixels above threshold $\delta_{\mathrm{pix}}$:
\begin{equation}
v_t = \frac{1}{|\Omega|} \sum_{p \in \Omega} \mathbb{I}\!\left(\left|\tilde{I}_t(p) - \tilde{I}_{t-1}(p)\right| > \delta_{\mathrm{pix}}\right),
\label{eq:motion-vfrac}
\end{equation}
where $1 \le t < T$, $v_0 = 0$, and $\mathbb{I}(\cdot)$ is the indicator function. From this motion curve, we locate low-motion pauses where $v_t$ stays below a threshold for at least $L_{\min}$ frames, and snap each VLM proposal to the nearest pause---shifting to the start or end of a motion burst when a proposal lands mid-motion. Proposals that cannot be snapped are dropped, duplicates on the same pause are merged at its midpoint, and the remaining boundaries split $\mathbf{V}$ into $N$ contiguous clips.

\noindent\textbf{3.~Context-anchored dense clip captioning.} For each clip, we densely sample frames (including the final frame) and prompt the VLM to summarize the start and end states, step-by-step events, dominant action, and whether the clip spans multiple subtasks. Each caption is conditioned on four anchors: the global goal $g$, the initial frame $I_0$, a uniform episode overview, and the previous clip's end state. This context preserves object identity across clips and prevents false completion labels.

\noindent\textbf{4.~Visually grounded sequence assembly.} Given all clip descriptions, the global goal $g$, and an episode overview, the VLM assembles the final subtask sequence $\mathcal{S} = \{(u_k, [s_k, e_k])\}_{k=1}^{K}$ by keeping or merging splits only at clip boundaries. Each subtask instruction $u_k$ is grounded in the clip descriptions and overview frames, stating the action, target object, and end state while keeping object placement separate from arm retraction.

\noindent\textbf{5.~Six-dimensional quality control.} A separate VLM verifier audits $\mathcal{S}$ against the global goal $g$ and overview frames without modifying the labels. It checks six criteria: omissions, ordering errors, hallucinations, instruction alignment, temporal plausibility, and visual verifiability, logging timestamps for any issue. An episode is accepted only if all six checks pass; flagged episodes are filtered out or sent for human review.

\subsection{Agentic Adaptation and Scalable Production}
\label{sec:data-infra}

As shown in Fig.~\ref{fig:data-engine}(b), we use coding agents to adapt the data engine to each new dataset with minimal manual effort. During preparation, the agent checks data formats, isolates evaluation splits, and initializes motion thresholds from the dataset's frame rate and motion statistics, while keeping all VLM prompts task-agnostic. On a small pilot batch, the agent diagnoses failure cases by checking boundary errors before captioning errors, separating pipeline bugs from faulty demonstrations. Parameter updates are kept only when they improve quality beyond run-to-run VLM variance without regressing on earlier samples. Once human review approves the pilot results, the pipeline runs in parallel across the full dataset with periodic quality audits and exports verified episodes in LeRobot format.

\subsection{Data Overview}
\label{sec:data-overview}

Fig.~\ref{fig:data-stats} summarizes the 12 public and in-house data sources used in Reflex-RUA, covering episode-level goals, native subtasks, and data-engine subtasks. For RoboDojo, we include only training demonstrations and isolate all evaluation splits during preparation (Sec.~\ref{sec:data-infra}). Across four public datasets and our in-house data, the data engine annotates 117.6K episodes totaling 2.01K hours, of which 87.6\% are real-world data by duration. Combined with native subtask labels, this yields 1.56M fine-grained subtasks. Together with the remaining goal-only datasets in Fig.~\ref{fig:data-stats}(c), the full corpus spans 10.7K hours of distinct footage for ReflexWAM, 188.3K subtask episodes across eight sources for the VLM advisor, and 161.1K subtask episodes across six sources for the fast judge. As shown in Fig.~\ref{fig:data-stats}(b), decomposed subtasks have a median duration of 4.7\,s compared to 60.8\,s for full episodes, giving ReflexWAM short, atomic manipulation units that S2 can invoke reliably.

\section{Experiments}
\label{sec:exprs}

We evaluate Reflex-RUA on RoboDojo~\cite{chen2026robodojo}, reporting success rate and progress score across all five dimensions. We further compare token usage, cost, and runtime against pure-agent baselines and ablate our core components.

\subsection{Experimental Setup}
\label{sec:exp-setup}

\subsubsection{Implementation Details}
\label{sec:exp-settings}

\begin{itemize}[leftmargin=1.5em,itemsep=2pt,topsep=3pt]
    \item \textbf{System~2 backbone.} Both Reflex-RUA-Turbo and Reflex-RUA-Flash use GPT-6.3 Astra~\cite{openai2026astra} as S2.
    \item \textbf{ReflexWAM.} ReflexWAM takes $384 \times 320$ multi-view images and predicts 40-step action chunks ($H = 40$ at 25\,Hz) in 10 denoising steps ($N_{\mathrm{w}} = 6$ warm-up and $N_{\mathrm{j}} = 4$ joint).
    \item \textbf{VLM advisor.} We fine-tune the Qwen3.5-9B language backbone with LoRA~\cite{hu2022lora} ($r = 8$) while freezing the vision encoder and projector, merge the weights, and serve it locally with vLLM~\cite{kwon2023vllm}.
    \item \textbf{Fast judge.} We fine-tune the Intern-Decision-4B language backbone for one epoch and deploy it as a separate local server, running one forward pass every 10 control steps (400\,ms at 25\,Hz).
\end{itemize}

\subsubsection{Evaluation Protocol}
\label{sec:exp-protocol}

RoboDojo contains 42 simulation tasks across five dimensions: 12 Generalization, 8 Precision, 8 Long-Horizon, 6 Memory, and 8 Open-Vocabulary tasks. Following the official RoboDojo RGB-only Agent Track rules, both modes use only calibrated head and wrist RGB images and proprioception, without simulator depth or fingertip force sensors. Each episode runs under a one-hour wall-clock budget that includes S2 latency. Because the simulator pauses while waiting for remote S2 API responses, wall-clock runtime mainly reflects multi-turn VLM latency rather than robot motion time. We report success rate and progress score in the SR / Score format, averaging across tasks within each dimension and weighting all dimensions equally. Alongside per-dimension scores, we report the four-dimension average excluding Open-Vocabulary (4D Avg., 34 tasks) and the five-dimension average across all 42 tasks (All).

\begin{table}[t!]
\centering
\caption{\textbf{Main results on RoboDojo (SR / Score, \%).} \textbf{4D Avg.} macro-averages the four Agent Track dimensions (34 tasks); \textbf{All} covers all five (42 tasks). Best and second-best are \textbf{bold} and \underline{underlined}.}
\label{tab:robodojo-main}
\footnotesize
\setlength{\tabcolsep}{3.8pt}
\renewcommand{\arraystretch}{1.18}
\resizebox{\textwidth}{!}{%
\begin{tabular}{l l l<{\hspace{1.4pt}} cccc c<{\hspace{1.4pt}} cc}
\toprule
 & & & \multicolumn{5}{c}{Capability Dimensions (SR / Score)} & \multicolumn{2}{c}{Average (SR / Score)} \\
\cmidrule(lr){4-8} \cmidrule(lr){9-10}
System & Arch. & Agent Model & Gen. & Prec. & Long-H. & Mem. & Open & \textbf{4D Avg.} & \textbf{All} \\
\midrule
\multicolumn{10}{l}{\textit{Action Policies (VLA / WAM)}} \\
\addlinespace[1.5pt]
GR00T N1.7~\cite{nvidia2026gr00tn17} & VLA & --- & 1.2 / 2.2 & 0.7 / 2.5 & 3.6 / 8.3 & 0.9 / 1.1 & 0.2 / 0.2 & 1.6 / 3.5 & 1.3 / 2.9 \\
$\pi_{0.5}$~\cite{pi05} & VLA & --- & 8.2 / 13.4 & 5.5 / 12.4 & 14.7 / 23.5 & 4.7 / 5.9 & 1.7 / 2.0 & 8.3 / 13.8 & 6.9 / 11.4 \\
OpenWAM-$\alpha$~\cite{Yu2026OpenWAM} & WAM & --- & 14.8 / 20.7 & 9.3 / 18.5 & 25.3 / 34.9 & 9.1 / 10.4 & 1.1 / 1.4 & 14.6 / 21.1 & 11.9 / 17.2 \\
VPP2~\cite{guo2026vpp2} & WAM & --- & 29.5 / 36.4 & 35.2 / 43.0 & 37.0 / 56.3 & 55.6 / 56.0 & 4.1 / 4.6 & 39.3 / 47.9 & 32.3 / 39.3 \\
Motubrain 2.0~\cite{motubrain2026wam} & WAM & --- & 39.2 / 46.6 & 35.8 / 44.9 & 35.8 / 55.1 & 52.9 / 53.2 & 5.9 / 6.6 & 40.9 / 50.0 & 33.9 / 41.3 \\
\midrule
\multicolumn{10}{l}{\textit{Agentic and Hierarchical RUA Systems}} \\
\addlinespace[1.5pt]
RoboProbe~\cite{zhang2026roboprobe} & Agent & GPT-6 Astra & 30.5 / 33.4 & 4.0 / 12.7 & 8.3 / 21.5 & 38.7 / 43.0 & 31.0 / 34.4 & 20.4 / 27.6 & 22.5 / 29.0 \\
PhysicalRSI~\cite{zhou2026physicalrsi} & Agent+VLA & GPT-6 Astra & 15.6 / 21.3 & 32.5 / 38.1 & 37.3 / 46.4 & 46.6 / 46.7 & --- & 33.0 / 38.1 & --- \\
WorldScape-R$^{2}$SI~\cite{manifold2026r2si} & Agent+WAM & GPT-6 Astra & 35.8 / 43.0 & 15.5 / 23.5 & 34.3 / 51.5 & 63.7 / 65.8 & --- & 37.3 / 45.9 & --- \\
PyRUA-Lean~\cite{si2026fewer} & Agent & GPT-6 Astra & 43.2 / 48.3 & 38.3 / 44.8 & 43.8 / 54.3 & 68.3 / 68.4 & --- & 48.4 / 53.9 & --- \\
SenseNova-RoboRSI~\cite{wen2026roborsi} & Agent+VLA & GPT-6 Astra & 48.8 / 54.9 & 32.0 / 40.2 & 52.5 / 66.4 & 63.3 / 67.0 & --- & 49.2 / 57.1 & --- \\
GO-3 Nano Preview~\cite{agibot2026go3nano} & Agent+WAM & Qwen3.5-2B & 33.7 / 36.5 & 76.0 / 78.7 & 53.5 / 68.2 & 63.7 / 64.5 & --- & 56.7 / 62.0 & --- \\
SOLVE-Base~\cite{li2026solve} & Agent & GPT-6.2 Astra & 63.7 / 68.9 & 59.0 / 64.7 & 62.8 / 72.6 & 92.7 / 93.0 & --- & 69.5 / 74.8 & --- \\
RPent-HarnessVLA~\cite{zhang2026harnessvla} & Agent+WAM & GPT-6.2 Astra & 68.5 / 73.2 & 74.3 / 77.9 & 65.5 / 76.7 & 79.0 / 79.6 & --- & 71.8 / 76.9 & --- \\
SOLVE~\cite{li2026solve} & Agent & GPT-6 Astra & 63.0 / 66.9 & 81.5 / 83.6 & 61.0 / 72.7 & 94.3 / 94.8 & --- & 75.0 / 79.5 & --- \\
PyRUA-REAL~\cite{wang2026pyruareal} & Agent & GPT-6 Astra & 55.3 / 60.7 & \textbf{92.0} / \textbf{93.0} & 73.0 / 84.6 & 86.7 / 87.4 & --- & 76.8 / 81.4 & --- \\
Mibot-RUA~\cite{xiaomi2026mibotrua} & Agent & GPT-6 Astra & 69.8 / 75.1 & 73.5 / 76.4 & 77.0 / \underline{87.1} & \underline{97.0} / \underline{97.2} & --- & 79.3 / 84.0 & --- \\
KnowinAgent-Uni Lite~\cite{zhang2026kard} & Agent & GPT-6.3 Astra & 79.3 / 81.8 & 81.0 / 82.0 & \underline{83.8} / 86.8 & 90.7 / 91.2 & --- & \underline{83.7} / \underline{85.5} & --- \\
HexaShell~\cite{gao2026hexashell} & Agent & GPT-6.2 Astra & \underline{80.0} / \underline{83.7} & \underline{84.0} / \underline{86.4} & \textbf{86.8} / \textbf{89.7} & \textbf{99.3} / \textbf{99.3} & --- & \textbf{87.5} / \textbf{89.8} & --- \\
\midrule
\rowcolor{mycolor_blue}
\textbf{Reflex-RUA-Turbo (Ours)} & Agent+WAM & GPT-6.3 Astra & \textbf{80.4} / \textbf{84.2} & 73.7 / 78.0 & 78.4 / 84.4 & 94.6 / 94.6 & 73.3 / 76.2 & 81.8 / 85.3 & \textbf{80.1} / \textbf{83.5} \\
\rowcolor{mycolor_blue}
\textbf{Reflex-RUA-Flash (Ours)} & Agent+WAM & GPT-6.3 Astra & 71.2 / 76.5 & 60.9 / 66.7 & 62.8 / 77.7 & 95.2 / 95.2 & 67.4 / 71.7 & 72.5 / 79.0 & \underline{71.5} / \underline{77.6} \\
\bottomrule
\end{tabular}
\vspace{-0.5em}
}\end{table}

\begin{table}[t!]
\centering
\caption{\textbf{Per-episode token usage, cost, and runtime on RoboDojo.} All systems use GPT-6.3 Astra as S2 for a matched comparison. Token counts and costs are equal-weighted five-dimension averages using API pricing per 1M tokens (\$8 input, \$0.40 cached input, \$40 output); runtime excludes resets and includes paused simulation time during S2 calls.}
\label{tab:efficiency}
\footnotesize
\renewcommand{\arraystretch}{1.12}
\setlength{\tabcolsep}{16.0pt}
\begin{tabular}{@{}l rrrr rr@{}}
\toprule
System & Input & Cached & Output & Total & Est. Cost (\$ / ep) & Runtime (min) \\
\midrule
RoboProbe~\cite{zhang2026roboprobe} & 3.15M & 0.24M & 0.02M & 3.41M & \$26.10 & 39.00 \\
HexaShell~\cite{gao2026hexashell} & 0.51M & 0.76M & 0.01M & 1.28M & \$5.02 & 17.42 \\
\midrule
\textbf{Reflex-RUA-Turbo (Ours)} & 0.28M & 0.98M & 0.02M & 1.28M & \$3.42 & 15.88 \\
\textbf{Reflex-RUA-Flash (Ours)} & 0.09M & 0.66M & 0.01M & \textbf{0.76M} & \textbf{\$1.52} & \textbf{11.91} \\
\bottomrule
\end{tabular}
\end{table}

\subsection{Main Results}
\label{sec:exp-main}

\noindent\textbf{Performance on RoboDojo.}
Table~\ref{tab:robodojo-main} compares Reflex-RUA-Turbo and Reflex-RUA-Flash against action policies and agentic robot systems on RoboDojo. Standalone VLA and WAM policies struggle across the benchmark, capping at 33.9\% overall success and staying below 6\% on Open-Vocabulary tasks. In contrast, Reflex-RUA-Turbo reaches 80.1\% success and an 83.5 progress score across all five dimensions. On the four-dimension Agent Track, Reflex-RUA-Turbo reaches 81.8\% (85.3 score), surpassing all other Agent+VLA and Agent+WAM systems by at least 10.0 points in SR and ranking third overall in success rate, while Reflex-RUA-Flash reaches 72.5\% (79.0 score). Reflex-RUA-Turbo also ranks first on Generalization at 80.4\% (84.2 score) and reaches 73.3\% (76.2 score) on Open-Vocabulary. Although pure-agent systems such as HexaShell remain stronger on Precision, Long-Horizon, and Memory tasks, Reflex-RUA delivers strong five-dimension accuracy at much lower cost and runtime.

\vspace{4pt}
\noindent\textbf{Token usage, cost, and runtime.}
Table~\ref{tab:efficiency} compares per-episode token usage, API cost, and runtime under the same GPT-6.3 Astra backbone. Pure-agent baselines remain expensive: RoboProbe~\cite{zhang2026roboprobe} spends \$26.10 and 39.00 minutes per episode (only 6.9\% cached input), and HexaShell still costs \$5.02 in 17.42 minutes (60.0\% cached input). Reflex-RUA-Turbo matches HexaShell's 1.28M total tokens yet achieves 77.5\% input cache reuse (0.98M vs.\ 0.28M uncached), lowering cost by 31.9\% to \$3.42 (86.9\% below RoboProbe) and runtime by 8.8\% to 15.88 minutes at 80.1\% success. Reflex-RUA-Flash pushes input cache reuse to 87.7\% and cuts total tokens by 40.6\% to 0.76M, reaching 71.5\% success at \$1.52 and 11.91 minutes---55.6\% cheaper and 25.0\% faster than Turbo (69.7\% and 31.6\% over HexaShell).

\begin{figure}[t!]
\centering
\includegraphics[width=\textwidth]{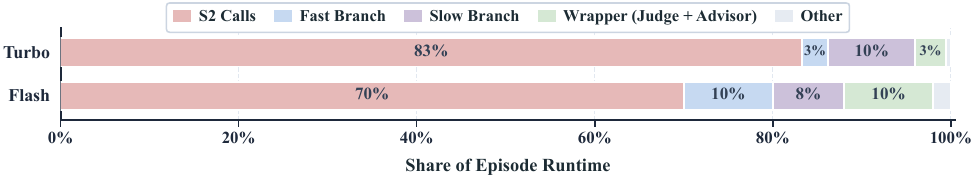}
\vspace{-1.65em}
\caption{\textbf{Per-episode runtime breakdown.} Share of episode runtime spent in each component for Reflex-RUA-Turbo and Reflex-RUA-Flash; S2 calls include slow-branch decisions.}
\label{fig:time-breakdown}
\end{figure}

\begin{table}[t!]
\centering
\captionsetup{singlelinecheck=true}
\caption{\textbf{Ablation of Reflex-RUA-Turbo (SR / Score, \%).} All variants use GPT-6.3 Astra as S2.}
\label{tab:mop-ablation}
\footnotesize
\setlength{\tabcolsep}{14.3pt}
\renewcommand{\arraystretch}{1.12}
\begin{tabular}{@{}l cccc c rr@{}}
\toprule
Variant & Fast & Slow & Advisor & Fast Judge & \textbf{All} & Cost (\$) & Runtime (min) \\
\midrule
Reflex-RUA-Turbo (a) & $\checkmark$ & --- & $\checkmark$ & $\checkmark$ & 29.8 / 34.4 & \$0.84 & 9.74 \\
Reflex-RUA-Turbo (b) & $\checkmark$ & $\checkmark$ & --- & $\checkmark$ & 72.3 / 76.0 & \$3.40 & 16.27 \\
Reflex-RUA-Turbo (c) & $\checkmark$ & $\checkmark$ & $\checkmark$ & --- & 75.7 / 79.4 & \$3.73 & 18.51 \\
\midrule
\textbf{Reflex-RUA-Turbo} & $\checkmark$ & $\checkmark$ & $\checkmark$ & $\checkmark$ & \textbf{80.1 / 83.5} & \$3.42 & 15.88 \\
\bottomrule
\end{tabular}
\vspace{-0.5em}
\end{table}

\noindent\textbf{Runtime breakdown.}
Fig.~\ref{fig:time-breakdown} breaks down episode runtime by component. Even with fast-branch offloading, waiting for S2 responses still dominates wall-clock time, taking 83\% in Reflex-RUA-Turbo and 70\% in Reflex-RUA-Flash. In contrast, the local wrapper adds only 3\% and 10\%, and the fast and slow branches together take 13\% and 18\%. Switching from Turbo to Flash shifts runtime away from S2, raising the fast-branch share from 3\% to 10\%. S2 latency thus remains the primary bottleneck. Further speedups will come mainly from faster S2 models and stronger fast policies that call S2 less often.

\subsection{Ablation Study}
\label{sec:exp-ablation}

\noindent\textbf{Component ablation.}
Table~\ref{tab:mop-ablation} ablates the core components of Reflex-RUA-Turbo with GPT-6.3 Astra. Removing the slow branch in variant~(a) is cheapest and fastest at \$0.84 and 9.74 minutes but drops to 29.8\% success, confirming that ReflexWAM alone cannot recover from execution failures, stalls, or tight geometric constraints. Both wrapper modules matter: the advisor mainly protects accuracy, while the fast judge mainly saves cost and runtime. Omitting the VLM advisor in variant~(b) drops success by 7.8 points to 72.3\% in 16.27 minutes at \$3.40, as misaligned instructions trigger unreliable fast-policy rollouts. Omitting the fast judge in variant~(c), where S2 instead sets its own review deadline for each ReflexWAM call (at most 8\,s), lowers success to 75.7\% and incurs the highest cost of \$3.73 and longest runtime of 18.51 minutes. Combining all components reaches 80.1\% success and 83.5 score at \$3.42 in 15.88 minutes.

\section{Conclusion and Limitations}
\label{sec:Conclusions}

In this report, we present Reflex-RUA, an efficient hierarchical RUA built around a frontier VLM and an evolvable execution harness. Supported by an agentic subtask data engine, our system unifies a fast--slow mixture-of-policies, a learnable wrapper of a VLM advisor and a fast judge, and offline recursive co-evolution. On RoboDojo, Reflex-RUA-Turbo reaches 80.1\% success (83.5 score) across all five dimensions, cutting API cost by 86.9\% over RoboProbe and 31.9\% over HexaShell; Reflex-RUA-Flash reaches 71.5\% success (77.6 score) while reducing cost by 69.7\% and runtime by 31.6\% over HexaShell. We hope Reflex-RUA provides a practical foundation for generalist robot agents that combine frontier reasoning with fast, low-cost control.

\noindent\textbf{Limitations.}~First, all evaluations are conducted in simulation, leaving real-robot validation for future work. S2 reviews and slow-branch calls also take several seconds: while simulation pauses during API calls, objects in dynamic real-world scenes may move before planned waypoints execute. Second, the slow branch relies on calibrated multi-view cameras for 3D point queries, making it sensitive to calibration drift, heavy occlusion, and uncalibrated hardware. Third, offline recursive co-evolution currently keeps ReflexWAM frozen; jointly updating the action policy alongside the harness and wrapper is an important next step.

\newpage
\clearpage
\bibliographystyle{IEEEtran}
\bibliography{main}

\end{document}